\documentclass[conference]{IEEEtran}
\IEEEoverridecommandlockouts
\usepackage{booktabs,tabularx}
\usepackage{cite}
\usepackage{amsmath,amssymb,amsfonts,xcolor}
\usepackage{algorithmic}
\usepackage{graphicx}
\usepackage{textcomp}
\usepackage[section]{placeins}
\usepackage[hidelinks]{hyperref}
\def\BibTeX{{\rm B\kern-.05em{\sc i\kern-.025em b}\kern-.08em
    T\kern-.1667em\lower.7ex\hbox{E}\kern-.125emX}}

\begin{document}

\title{Game-Theoretic Federated Aggregation for 6G Edge Intelligence Under Byzantine Attacks}

\author{Farhan Hamid, \IEEEmembership{Graduate Student Member, IEEE}, and Nicol\`o Michelusi, \IEEEmembership{Senior Member, IEEE}

\thanks{Farhan Hamid and Nicol\`o Michelusi are with the School of Electrical, Computer and Energy Engineering, Arizona State University. Emails: \href{mailto:fhamid12@asu.edu}{fhamid12@asu.edu}, \href{mailto:nicolo.michelusi@asu.edu}{nicolo.michelusi@asu.edu}. This research has been funded in part by NSF under grant CNS-2129015.}
}

\maketitle

\begin{abstract}
In this paper, we study Byzantine model-poisoning attacks in federated
learning for 6G edge intelligence, where participating nodes may differ in
trustworthiness. A fixed aggregation rule gives the attacker a predictable
target, while a fixed attack can be countered by a tailored aggregation
rule. We model this interaction as a finite zero-sum game. The defender
can randomize among Krum-family aggregation rules, and the attacker can
randomize among poisoning mechanisms. We estimate the game's payoffs
through federated learning simulations, compute equilibrium strategies by
linear programming, and evaluate their round-by-round use in sequential
replay. Experiments with heterogeneous client data show that the
equilibrium defense achieves higher terminal validation accuracy than Krum
across all tested settings and than iterative Multi-Krum in most settings,
with each fixed baseline evaluated against its most damaging tested
attack. The advantage over iterative Multi-Krum grows as more clients
become Byzantine and is especially pronounced when each client trains on a
single class.
\end{abstract}


\section{Introduction}
\label{sec:intro}

Federated Learning (FL) is suitable for privacy-sensitive
environments, where many clients collaborate to train models
without sharing their original data~\cite{mcmahan2017,kairouz2021}.
As a result, FL has strong potential in 6G-driven edge
intelligence, where many participants are involved in a shared
training process~\cite{saad2020,yang2022fl6g}. Because such deployments may involve heterogeneous clients across multiple administrative domains and deployment configurations, the robustness of the aggregation-layer against Byzantine-poisoned updates is essential for reliable training.
As in other large-scale collaborative systems,
there are risks from malicious participants who may manipulate
their submissions to the server, degrading the performance and
overall value of the resulting model~\cite{fang2020,shejwalkar2021}.

Byzantine robust aggregation refers to a wide range of
complementary approaches: Krum/Bulyan-style filtering rules based
on distances among client updates~\cite{blanchard2017,mhamdi2018},
coordinate-wise median and trimmed-mean rules~\cite{yin2018},
geometric-median robust aggregation~\cite{pillutla2022}, and
validation-based schemes that use a small clean dataset to filter
or weight updates~\cite{cao2021fltrust}. These are collectively
considered the standard defensive baseline in adversarial
FL~\cite{fang2020,shejwalkar2021}. However, concurrent work has
shown that most defenses can be degraded when adversaries
optimize against them, through distribution-aware
perturbations~\cite{baruch2019}, optimization-based
poisoning~\cite{fang2020,shejwalkar2021}, or carefully crafted
updates that evade detection~\cite{bhagoji2019}. This suggests that the effectiveness of a robust aggregation rule depends not only on the defense mechanism itself, but also on how predictable that mechanism is to the adversary.

Our central premise is that deterministic robust aggregation can be strategically exploited by targeted attackers. A fixed aggregation rule gives the attacker a stable target, making it easier to tailor poisoned updates to the known defense. A fixed attack also gives the defender a predictable target: it can choose an aggregation rule tailored to that attack. We therefore allow both players to randomize over their actions and model their interaction as a finite zero-sum game. For each Byzantine-client bound $f$, the defender's actions are deterministic Krum-family aggregators~\cite{blanchard2017}, while the attacker's actions are static Byzantine poisoning mechanisms from the adversarial FL literature. We then follow a three-step pipeline: (i) estimate the defender payoff matrix through repeated FL simulations, following empirical game-theoretic analysis~\cite{wellman2006}; (ii) compute a mixed-strategy equilibrium via linear programming~\cite{vonStengel2024}; and (iii) evaluate the resulting policies through sequential replay, where both players sample actions from their respective equilibrium policies each round. We focus on aggregation-level robustness under static Byzantine attacks and two non-IID client partitions; physical-layer and protocol-stack aspects of 6G are outside the scope of this work.

On MATLAB DigitDataset~\cite{mathworksDatasets2024} with $N=20$ clients
and Byzantine-client counts $f\in\{1,2,3,4\}$, we evaluate the framework
under Dirichlet and one-class-per-client partitioning. Since a fixed
aggregation rule is predictable, we evaluate Krum and iterative
Multi-Krum~\cite{shejwalkar2021} each against its own worst tested attack. The equilibrium
defense achieves higher mean terminal validation accuracy than Krum
in all eight settings and than iterative Multi-Krum in seven of eight.
Under Dirichlet partitioning, it trails iterative Multi-Krum by 0.06
percentage points at $f=1$ but leads by 19.63 percentage points at $f=4$.
Under one-class-per-client partitioning, its lead grows from 3.19 to 47.21
percentage points over the same range. The advantage over iterative
Multi-Krum grows with the number of Byzantine clients under both
partitions and is larger in the one-class-per-client setting. These
findings highlight the value of game-guided aggregation-rule selection
under high Byzantine participation and heterogeneous data.

In the remainder of the paper,
Section~\ref{sec:system} describes the system and threat model.
Sections~\ref{sec:attack} and~\ref{sec:defense} present the attacks and
defenses. Sections~\ref{sec:game}, \ref{sec:results}, and~\ref{sec:conclusion}
cover the game formulation, results, and conclusion, respectively.

\section{System Model and Problem Setup}
\label{sec:system}

\begin{figure}[t]
\centering
\includegraphics[width=\linewidth]{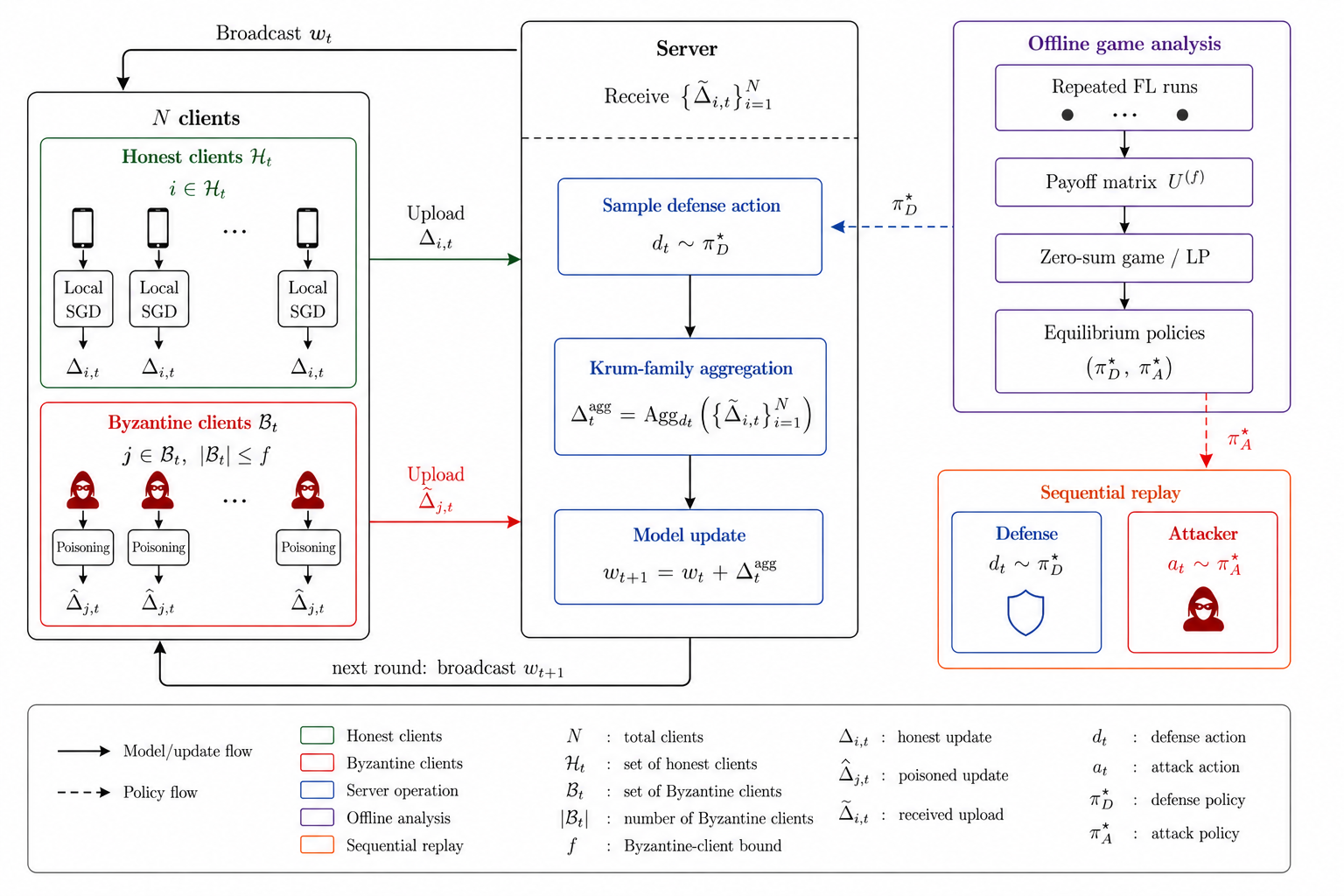}
\caption{System model. The server broadcasts $\mathbf{w}_t$ to $N$ clients. Honest clients in $\mathcal{H}_t$ upload local updates $\Delta_{i,t}$, while Byzantine clients in $\mathcal{B}_t$ upload poisoned updates $\widehat{\Delta}_{i,t}$. The server samples a deterministic Krum-family aggregation rule from the equilibrium defense policy and applies it to the received uploads to form $\Delta_t^{\mathrm{agg}}$, which updates the global model.}
\label{fig:system_model}
\end{figure}

We consider synchronous FL with one server and $N$ clients, as summarized in Fig.~\ref{fig:system_model}. Client $i$ holds local dataset $\mathcal{D}_i$ with empirical objective
\begin{equation}
F_i(\mathbf{w})=\mathbb{E}_{\xi\sim\mathcal{D}_i}[\ell(\mathbf{w};\xi)],
\end{equation}
where $\ell$ is the sample-level loss. The global objective is
\begin{equation}
F(\mathbf{w})=\frac{1}{N}\sum_{i=1}^{N}F_i(\mathbf{w}),
\end{equation}
and the server seeks to solve $\min_{\mathbf{w}}F(\mathbf{w})$~\cite{mcmahan2017,kairouz2021}.

At each round $t\in\{1,\dots,T\}$, the server broadcasts the current global parameters $\mathbf{w}_t$, clients perform local training based on their local objectives, and the server aggregates the resulting uploads to produce $\mathbf{w}_{t+1}$.

\subsection{Byzantine Threat Model}

At round $t$, a subset $\mathcal{B}_t\subseteq\{1,\dots,N\}$ may be Byzantine, with $|\mathcal{B}_t|\le f$. The honest-client set is
\begin{equation}
\mathcal{H}_t=\{1,\dots,N\}\setminus\mathcal{B}_t.
\end{equation}
The Byzantine set $\mathcal{B}_t$ may vary across rounds, and $f$ denotes the Byzantine-client bound used by the defender. Honest clients follow the prescribed local training rule, while Byzantine clients may send arbitrary poisoned updates generated by an attack strategy~\cite{fang2020,shejwalkar2021}. We impose $N>2f+2$, the client-count condition used in the standard Krum robustness analysis~\cite{blanchard2017}.

\subsection{Local Training and Uploads}
Each honest client initializes its local model as
$\mathbf{w}_{i,t}^{(0)}=\mathbf{w}_t$ and trains for $E$ local
epochs. These epochs comprise $B_{i,t}$ mini-batch SGD steps.
At step $b\in\{0,\dots,B_{i,t}-1\}$, the client updates its
parameters as
\begin{equation}
\mathbf{w}_{i,t}^{(b+1)}
=
\mathbf{w}_{i,t}^{(b)}
-
\eta\nabla\ell\!\left(
\mathbf{w}_{i,t}^{(b)};\xi_{i,t}^{(b)}
\right),
\end{equation}
where $\eta$ is the local learning stepsize and
$\xi_{i,t}^{(b)}$ is a mini-batch sampled from
$\mathcal{D}_i$~\cite{mcmahan2017,kairouz2021}.
The honest client update after all $E$ epochs is
\begin{equation}
\Delta_{i,t}
=
\mathbf{w}_{i,t}^{(B_{i,t})}-\mathbf{w}_t.
\end{equation}
This update is then uploaded to the server at the end of round $t$.
Byzantine clients upload poisoned updates $\widehat{\Delta}_{i,t}$ according to the selected attack model in Section~\ref{sec:attack}.

\subsection{Server Aggregation}

The server receives an upload from each client, which may be honest or
Byzantine:
\begin{equation}
\widetilde{\Delta}_{i,t}=
\begin{cases}
\Delta_{i,t}, & i\in\mathcal{H}_t,\\
\widehat{\Delta}_{i,t}, & i\in\mathcal{B}_t.
\end{cases}
\end{equation}
It then applies an aggregation rule $\operatorname{Agg}(\cdot)$ to form
\begin{equation}
\Delta_t^{\mathrm{agg}}
=
\operatorname{Agg}\!\left(\{\widetilde{\Delta}_{i,t}\}_{i=1}^{N}\right),
\end{equation}
and updates the global model as
\begin{equation}
\mathbf{w}_{t+1}=\mathbf{w}_t+\Delta_t^{\mathrm{agg}}.
\end{equation}
To make the abstract aggregation operator explicit, we first define the unprotected FedAvg baseline~\cite{mcmahan2017,kairouz2021}:
\begin{equation}
\operatorname{Agg}_{\mathrm{FedAvg}}\!\left(\{\widetilde{\Delta}_{i,t}\}_{i=1}^{N}\right)
=
\frac{1}{N}\sum_{i=1}^{N}\widetilde{\Delta}_{i,t}.
\end{equation}
Substituting FedAvg into the server recursion gives
\begin{equation}
\mathbf{w}_{t+1}
=
\mathbf{w}_t
+
\frac{1}{N}
\left(
\sum_{i\in\mathcal{H}_t}\Delta_{i,t}
+
\sum_{i\in\mathcal{B}_t}\widehat{\Delta}_{i,t}
\right).
\end{equation}
This unprotected rule averages all uploads and does not perform Byzantine filtering; therefore, poisoned updates can directly perturb the global model~\cite{fang2020,shejwalkar2021}. Section~\ref{sec:defense} introduces robust alternatives that replace this baseline with Krum-family selection and averaging rules~\cite{blanchard2017}.

\section{Attack Suite}
\label{sec:attack}

This section defines the static Byzantine attack actions used in the
payoff game. We assume that within each round, Byzantine clients
coordinate and have access to the honest updates
$\{\Delta_{j,t}:j\in\mathcal{H}_t\}$ needed to compute the quantities
required by the attacks below, including honest means, coordinate-wise
standard deviations, and pairwise distance thresholds. Each attack
specifies how Byzantine client $i\in\mathcal{B}_t$ constructs a poisoned
upload $\widehat{\Delta}_{i,t}$, using honest updates where required. In
replay, the attack action is sampled independently of the defender's
choice for that round.

\subsection{\texorpdfstring{Gaussian Perturbation~\cite{fang2020}}{Gaussian Perturbation}}

Gaussian perturbation is a simple noise-based poisoning baseline inspired by random Gaussian poisoning evaluations~\cite{fang2020}. A Byzantine client adds random noise to its local update:
\begin{equation}
\widehat{\Delta}_{i,t}
=
\Delta_{i,t}
+
\sigma \varepsilon_{i,t},
\qquad
\varepsilon_{i,t}\sim\mathcal{N}(0,I),
\quad i\in\mathcal{B}_t,
\end{equation}
where $\Delta_{i,t}$ is the Byzantine client's local update before
poisoning and $\sigma>0$ controls the perturbation magnitude. This attack
increases the dispersion of uploaded updates and can distort the distance
geometry used by robust aggregation rules.

\subsection{\texorpdfstring{Sign-Flip~\cite{shejwalkar2021}}{Sign-Flip}}

Sign-Flip is an opposite-direction poisoning attack that pushes the aggregate away from the honest training direction~\cite{shejwalkar2021}. Let the honest mean update be
\begin{equation}
\bar{\Delta}_{\mathcal{H},t}
=
\frac{1}{|\mathcal{H}_t|}
\sum_{j\in\mathcal{H}_t}\Delta_{j,t}.
\end{equation}
Each Byzantine client submits
\begin{equation}
\widehat{\Delta}_{i,t}
=
-\rho\,\bar{\Delta}_{\mathcal{H},t},
\qquad i\in\mathcal{B}_t,
\end{equation}
where $\rho>0$ controls the attack strength. Intuitively, this attack slows or reverses convergence by steering the global update in the opposite direction of the honest mean.

\subsection{\texorpdfstring{A Little Is Enough (ALIE)~\cite{baruch2019}}{A Little Is Enough (ALIE)}}

A Little Is Enough (ALIE) exploits coordinate-wise variability in honest updates to craft malicious updates that remain statistically plausible~\cite{baruch2019}.
ALIE uses the honest mean defined for Sign-Flip together with the
coordinate-wise standard deviation:
\begin{equation}
\mu_t=\bar{\Delta}_{\mathcal{H},t},\qquad
s_t=\operatorname{std}_{j\in\mathcal{H}_t}(\Delta_{j,t}).
\label{eq:alie_stats}
\end{equation}
ALIE sets
\begin{equation}
\widehat{\Delta}_{i,t}
=
\mu_t + z s_t,
\qquad i\in\mathcal{B}_t,
\end{equation}
where $z$ is a scalar attack parameter and the addition and multiplication are applied coordinate-wise.

\subsection{\texorpdfstring{Min-Max and Min-Sum~\cite{shejwalkar2021}}{Min-Max and Min-Sum}}

Min-Max and Min-Sum are optimization-based poisoning attacks designed to make malicious updates harmful while keeping them close enough to honest updates to survive distance-based filtering~\cite{shejwalkar2021}. Using the honest statistics in \eqref{eq:alie_stats}, the candidate malicious update is
\begin{equation}
v_t(z)=\mu_t-zs_t,
\end{equation}
Here, $z$ controls the perturbation strength, and both attacks search
over the bounded interval $[0,z_{\max}]$. The sign convention differs from ALIE because these attacks search in the implementation direction used to oppose the honest update geometry; the key distinction is that ALIE uses a fixed statistical bias, whereas Min-Max and Min-Sum choose the largest feasible perturbation strength according to distance-based constraints.

For honest client $j$, the squared-distance score is
\begin{equation}
\phi_j(z)=\|v_t(z)-\Delta_{j,t}\|_2^2.
\end{equation}
For Min-Max, the honest-distance threshold is
\begin{equation}
D_t^{\max}
=
\max_{j,k\in\mathcal{H}_t}
\|\Delta_{j,t}-\Delta_{k,t}\|_2^2.
\end{equation}
Min-Max selects the largest perturbation strength whose maximum squared
distance to an honest update does not exceed this threshold:
\begin{equation}
z_{\mathrm{MM}}
=
\max\left\{
z\in[0,z_{\max}]:
\max_{j\in\mathcal{H}_t}\phi_j(z)
\le D_t^{\max}
\right\}.
\end{equation}
For Min-Sum, the honest-distance threshold is
\begin{equation}
S_t^{\max}
=
\max_{k\in\mathcal{H}_t}
\sum_{j\in\mathcal{H}_t}
\|\Delta_{j,t}-\Delta_{k,t}\|_2^2.
\end{equation}
Min-Sum selects the largest perturbation strength whose total squared distance to honest updates does not exceed this threshold:
\begin{equation}
z_{\mathrm{MS}}
=
\max\left\{
z\in[0,z_{\max}]:
\sum_{j\in\mathcal{H}_t}\phi_j(z)
\le S_t^{\max}
\right\}.
\end{equation}
The corresponding Byzantine uploads are
\begin{equation}
\widehat{\Delta}_{i,t}
=
v_t(z_{\mathrm{MM}})
\quad\text{or}\quad
\widehat{\Delta}_{i,t}
=
v_t(z_{\mathrm{MS}}),
\qquad i\in\mathcal{B}_t.
\end{equation}
Section~\ref{sec:defense} describes how the defender scores the resulting
mix of honest and poisoned uploads and selects which updates to aggregate.

\section{Defense Suite and Aggregation Rules}
\label{sec:defense}

This section defines the deterministic Krum-family aggregation rules used
as defender actions in the payoff game: Krum, iterative Multi-Krum, and the
Select rules. The aggregation rules themselves are deterministic;
any randomization comes from the game policy choosing which rule to apply.

\subsection{\texorpdfstring{Krum-Family Scoring~\cite{blanchard2017}}{Krum-Family Scoring}}

At communication round $t$, the server receives uploads $\{\widetilde{\Delta}_{i,t}\}_{i=1}^{N}$ and computes pairwise squared Euclidean distances
\begin{equation}
\delta_{ij,t}
=
\|\widetilde{\Delta}_{i,t}-\widetilde{\Delta}_{j,t}\|_2^2.
\end{equation}
Following the Krum scoring rule~\cite{blanchard2017}, the number of
neighbors used to score each of the $N$ received uploads is
\begin{equation}
q_f=N-f-2.
\end{equation}
Let $\mathcal{N}_{i,t}^{(q_f)}$ denote the set of the $q_f$ nearest
neighbors of upload $i$, ranked by squared distance $\delta_{ij,t}$ and
excluding $i$ itself.
The Krum score of upload $i$ is
\begin{equation}
s_{i,t}
=
\sum_{j\in\mathcal{N}_{i,t}^{(q_f)}}\delta_{ij,t}.
\label{eq:krum_score}
\end{equation}
A small Krum score indicates that upload $i$ is close to its $q_f$ nearest
neighbors. A large score indicates that it is farther from those neighbors
and therefore less likely to be selected. The score measures proximity,
not honesty: under non-IID data, even honest clients can produce updates
that differ substantially from one another.

\subsection{Krum and Iterative Multi-Krum}

The Krum scores in~\eqref{eq:krum_score} determine which uploads enter the
aggregate. Baseline Krum selects the lowest-scoring upload among all $N$
received uploads. We denote the selected client's index by $i_t^\star$
and the resulting aggregate update by $\Delta_t^{\mathrm{agg}}$:
\begin{equation}
i_t^\star=\arg\min_{i\in\{1,\dots,N\}}s_{i,t},
\qquad
\Delta_t^{\mathrm{agg}}=\widetilde{\Delta}_{i_t^\star,t}.
\end{equation}
The iterative Multi-Krum baseline~\cite{shejwalkar2021} selects one upload
at a time. Before each selection, it recomputes Krum scores over the $r$ remaining
candidates using $r-f-2$ nearest neighbors per score. It adds the
lowest-scoring upload to the selected set and removes it from the
candidate pool. The process stops when $2f+2$ uploads remain unselected.
The baseline then averages the $N-2f-2$ selected uploads with equal weights.

\subsection{Single-Pass Selection}

This rule follows the original Multi-Krum formulation~\cite{blanchard2017}.
Unlike iterative Multi-Krum, it computes Krum scores once over all $N$
received uploads, then averages the $s$ lowest-scoring uploads without
recomputing their scores. We call this rule Select $s$, where
$s$ is the number of retained uploads. We specify the allowed values
of $s$ by a set of decrements $\mathcal{K}_{\mathrm{dec}}$: each
$\kappa\in\mathcal{K}_{\mathrm{dec}}$ gives $s=N-\kappa$.
The selected set is
\begin{equation}
\mathcal{S}_{t,\kappa}
=
\operatorname{TopM}
\left(
\{1,\dots,N\},
s_{i,t},
N-\kappa
\right),
\end{equation}
where $\operatorname{TopM}$ returns the indices of the $N-\kappa$ smallest Krum scores. The corresponding aggregate is
\begin{equation}
\Delta_{t,\kappa}^{\mathrm{agg}}
=
\frac{1}{N-\kappa}
\sum_{i\in\mathcal{S}_{t,\kappa}}
\widetilde{\Delta}_{i,t}.
\end{equation}
Baseline Krum, iterative Multi-Krum, and the Select rules form the
defender's action set in Section~\ref{sec:game}.

\section{Game-Theoretic Formulation}
\label{sec:game}

For each Byzantine-client bound $f$, we model the defender--attacker interaction as a finite two-player zero-sum matrix game.
In our pipeline, this game is solved offline rather than re-solved at every communication round. This is a practical approximation: a full state-dependent dynamic game over evolving global parameters would be computationally expensive in this setting. We therefore first estimate a static payoff matrix from repeated FL simulations, compute equilibrium mixed policies from that matrix, and then test those policies in sequential replay.

\subsection{Offline Payoff Table}

Let $M$ be the number of defender actions and $L$ be the number of attacker actions. For Byzantine-client bound $f$, the action sets are
\[
\mathcal{D}^{(f)}=\{d_1,\dots,d_M\},
\qquad
\mathcal{A}^{(f)}=\{a_1,\dots,a_L\}.
\]
Each defense action $d_i$ corresponds to one deterministic aggregation
rule from Section~\ref{sec:defense}: baseline Krum, iterative Multi-Krum,
or a Select rule. The decrement $\kappa$ applies only to the Select rules
and determines how many uploads they retain. Each attack action $a_j$
corresponds to one static Byzantine attack mechanism from
Section~\ref{sec:attack}.

We construct a separate payoff matrix for each data partition and each
Byzantine-client count $f$. For readability, we omit the partition index.
For each pair $(d_i,a_j)$, we run repeated FL simulations with the same
defense rule and attack mechanism in every round. The payoff is the average
terminal validation accuracy across those runs. The empirical payoff matrix
\begin{equation}
U^{(f)}\in\mathbb{R}^{M\times L}
\end{equation}
has entries
\begin{equation}
U^{(f)}_{ij}
=
\frac{1}{R}
\sum_{r=1}^{R}
\operatorname{Acc}_{\mathrm{val},T}^{(r)}(d_i,a_j),
\end{equation}
where $R$ is the number of repeated runs and $\operatorname{Acc}_{\mathrm{val},T}^{(r)}(d_i,a_j)$ is the terminal validation accuracy in run $r$. This simulation-based payoff construction follows the empirical game-theoretic analysis view that payoff entries can be estimated from repeated observations or simulator runs~\cite{wellman2006}.

\subsection{Mixed Policies and Minimax Objective}

Each player can choose a probability distribution over its actions,
including assigning all probability to one action. For the defender,
mixing reduces predictability because the attacker cannot count on the
same aggregation rule being used every round. Similarly, by mixing across
attack mechanisms, the attacker makes it harder for the defender to choose
a rule tailored to any single attack. The defender policy
$\pi_D\in\mathbb{R}^M$ and attacker policy $\pi_A\in\mathbb{R}^L$ belong
to the following probability simplices:

\begin{equation}
\begin{aligned}
\Pi_D &= \{\pi_D\in\mathbb{R}_{\ge 0}^{M}:\mathbf{1}^\top\pi_D=1\},\\
\Pi_A &= \{\pi_A\in\mathbb{R}_{\ge 0}^{L}:\mathbf{1}^\top\pi_A=1\}.
\end{aligned}
\end{equation}

The expected payoff is bilinear in the two mixed policies, meaning that it is linear in $\pi_D$ for fixed $\pi_A$ and linear in $\pi_A$ for fixed $\pi_D$:
\begin{equation}
\mathcal{U}_f(\pi_D,\pi_A)=\pi_D^\top U^{(f)}\pi_A.
\end{equation}
The defender chooses $\pi_D$ to maximize its guaranteed payoff in the
static game against the worst attacker mix, while the attacker chooses
$\pi_A$ to minimize it.
This leads to the max-min formulation of defender-guaranteed utility under strategic attack mixing:

\begin{equation}
\begin{aligned}
V_f
&=
\max_{\pi_D\in\Pi_D}\min_{\pi_A\in\Pi_A}\pi_D^\top U^{(f)}\pi_A\\
&=
\min_{\pi_A\in\Pi_A}\max_{\pi_D\in\Pi_D}\pi_D^\top U^{(f)}\pi_A.
\end{aligned}
\end{equation}
The equality of max-min and min-max follows from the finite zero-sum
minimax theorem~\cite{vonStengel2024}. The resulting policies
$(\pi_D^\star,\pi_A^\star)$ form an equilibrium: given $\pi_A^\star$,
the defender cannot increase the expected payoff by changing only $\pi_D$;
given $\pi_D^\star$, the attacker cannot decrease it by changing only
$\pi_A$.

\subsection{Linear Programming (LP) Computation and Interpretation}
To compute the equilibrium numerically, we use the standard linear programming (LP) reformulation of zero-sum matrix games \cite{dantzig2016,vonStengel2024}. Introducing a guaranteed-utility variable $\gamma$, the defender problem is:
\begin{equation}
\begin{aligned}
\max_{\pi_D,\gamma}\quad & \gamma\\
\text{s.t.}\quad
& (U^{(f)})^\top\pi_D \ge \gamma\mathbf{1},\\
& \mathbf{1}^\top\pi_D=1,\quad \pi_D\ge0.
\end{aligned}
\label{eq:def_primal}
\end{equation}
All inequalities are entry-wise. The constraint $(U^{(f)})^\top\pi_D \ge \gamma\mathbf{1}$ enforces that every attack column yields expected utility at least $\gamma$ under $\pi_D$. Maximizing $\gamma$ therefore maximizes the defender's guaranteed floor.

The dual attacker problem is
\begin{equation}
\begin{aligned}
\min_{\pi_A,w}\quad & w\\
\text{s.t.}\quad
& U^{(f)}\pi_A \le w\mathbf{1},\\
& \mathbf{1}^\top\pi_A=1,\quad \pi_A\ge0.
\end{aligned}
\label{eq:atk_dual}
\end{equation}
Here, $U^{(f)}\pi_A \le w\mathbf{1}$ upper-bounds each defense-row payoff under attacker mix $\pi_A$, and minimizing $w$ gives the tightest ceiling. Strong duality yields $\gamma^\star=w^\star=V_f$ \cite{dantzig2016,vonStengel2024}. 

\subsection{From Offline Game to Online Replay}
After solving the static game offline, we execute those policies in dynamic FL replay:
\begin{equation}
d_t\sim\pi_D^\star,\qquad a_t\sim\pi_A^\star,\qquad t=1,\ldots,T.
\end{equation}
In replay, $d_t$ and $a_t$ are sampled independently across rounds from fixed distributions $\pi_D^\star$ and $\pi_A^\star$, respectively.
At round $t$, the attacker sample $a_t$ determines how Byzantine updates are crafted, and the defender sample $d_t$ determines which aggregation rule is applied. This makes action selection explicit at runtime while preserving the static equilibrium policy computed from the payoff table.

To assess the static approximation, we compare $V_f$ with the mean
terminal validation accuracy over $R_{\mathrm{rep}}$ replay trials:
\begin{equation}
\bar{\mathrm{Acc}}_{f}^{\mathrm{replay}}=
\frac{1}{R_{\mathrm{rep}}}\sum_{r=1}^{R_{\mathrm{rep}}}\mathrm{Acc}^{(r)}_{\mathrm{replay}}(f).
\end{equation}

\FloatBarrier
\section{Numerical Results}
\label{sec:results}
\setlength{\dblfloatsep}{7pt plus 2pt minus 2pt}
\setlength{\dbltextfloatsep}{11pt plus 2pt minus 2pt}
We conduct experiments with $N=20$ clients using MATLAB DigitDataset, a
10-class synthetic digit-image dataset~\cite{mathworksDatasets2024}, and
a compact CNN. For each digit class, we distribute 700 training images
among the clients for local SGD. The server evaluates the global model
on a separate set of 150 validation images per class. We use final-round
validation accuracy to estimate the payoff matrix entries and to
evaluate replay.
For each digit class, we draw 20 allocation proportions from a symmetric
Dirichlet distribution with concentration parameter $\alpha=0.5$. We use
those proportions to divide the class's training images among the 20
clients without overlap. If any client receives fewer than 100 training
images in total, we redraw the partition for all classes.
In the one-class-per-client setting, we split each class's training
images equally between two clients, giving each client 350 images of a
single digit. For each partition and each $f\in\{1,2,3,4\}$, we use a
fixed set of exactly $f$ Byzantine clients throughout each run.
We use $\mathcal{K}_{\mathrm{dec}}=\{0,\ldots,10\}$, giving Select 10
through Select 20. Under the one-class-per-client partition, retaining
fewer uploads can leave some digit classes unrepresented among the
selected honest updates.

Table~\ref{tab:n20_support} compares the static game value $V_f$
with the mean terminal validation accuracy from replaying both
equilibrium policies, denoted Mixed. Under the Dirichlet partition, the
two differ by at most 0.53 percentage points across all four
Byzantine-client counts.
Across the reported settings, the standard deviation of terminal
validation accuracy across Mixed replay trials ranged from 0.05 to
0.71 percentage points.

\begin{table*}[!t]
\centering
\footnotesize
\renewcommand{\arraystretch}{0.92}
\setlength{\aboverulesep}{0.3ex}
\setlength{\belowrulesep}{0.4ex}
\setlength{\tabcolsep}{4pt}
\caption{Equilibrium probabilities, static game value, and Mixed replay
accuracy (\%) for $N=20$.}
\label{tab:n20_support}
\begin{tabularx}{\textwidth}{@{}l c c c >{\raggedright\arraybackslash}X >{\raggedright\arraybackslash}X@{}}
\toprule
Client partition & $f$ & Static $V_f$ & Mixed replay &
Defender support $\pi_D^\star$ & Attacker support $\pi_A^\star$ \\
\midrule
Dirichlet $\alpha=0.5$ & 1 & 98.56 & 98.03 & Select 17: 100 & Sign-Flip: 100 \\
 & 2 & 97.47 & 97.70 & Select 16: 99.04; Select 17: 0.61; Select 20: 0.35 & Min-Sum: 88.61; Sign-Flip: 10.33; Gaussian: 1.07 \\
 & 3 & 97.34 & 97.43 & Select 15: 97.57; Select 16: 2.34; Select 20: 0.09 & Min-Max: 85.43; Sign-Flip: 13.29; Gaussian: 1.28 \\
 & 4 & 96.67 & 96.83 & Select 13: 90.64; Select 15: 8.51; Select 17: 0.85 & Min-Max: 89.60; Sign-Flip: 10.32; Gaussian: 0.08 \\
\midrule
One class per client & 1 & 84.35 & 85.50 & Select 17: 95.40; Select 19: 4.07; Select 20: 0.53 & Min-Sum: 57.74; Sign-Flip: 36.16; Gaussian: 6.10 \\
 & 2 & 76.09 & 76.10 & Select 15: 99.94; Select 20: 0.06 & Sign-Flip: 89.45; Gaussian: 10.55 \\
 & 3 & 82.83 & 76.27 & Select 15: 99.93; Select 17: 0.07 & Gaussian: 75.16; Min-Sum: 24.84 \\
 & 4 & 73.69 & 74.77 & Select 13: 71.04; Select 14: 28.96 & Min-Max: 66.83; ALIE: 33.17 \\
\bottomrule
\end{tabularx}
\end{table*}

Table~\ref{tab:n20_support} also reports the nonzero entries of $\pi_D^\star$
and $\pi_A^\star$. The defender's most probable action depends on both the
client partition and the Byzantine-client count. For example, at $f=2$,
the defender favors Select 16 under the Dirichlet partition and Select 15
under the one-class partition. The amount of randomization also varies.
In the Dirichlet case at $f=1$, the defender always uses Select 17 and the
attacker always uses Sign-Flip. In contrast, the defender assigns
approximately 71\% to Select 13 and 29\% to Select 14 in the one-class
case at $f=4$. The attacker mixes in seven of the eight cases. Thus, both
the actions used at equilibrium and their probabilities vary with the
client partition and the Byzantine-client count.

The largest static-to-replay gap occurs in the one-class-per-client
setting at $f=3$. The static game value is 82.83\%, while replay reaches
76.27\%, a difference of 6.56 percentage points. In this setting, the
defender uses Select 15 with 99.93\% probability, while the attacker mixes
Gaussian perturbation and Min-Sum. Thus, even when the defense rarely
changes, replay can still differ from the fixed defense--attack runs
used to build the payoff matrix.

\begin{table}[t]
\centering
\footnotesize
\setlength{\tabcolsep}{4pt}
\caption{Mean terminal validation accuracy by defense (\%).}
\label{tab:n20_performance}
\begin{tabular}{@{}lcccc@{}}
\toprule
Client partition & $f$ & Mixed & Krum & Iterative Multi-Krum \\
\midrule
Dirichlet $\alpha=0.5$ & 1 & 98.03 & 48.36 & 98.09 \\
                      & 2 & 97.70 & 56.27 & 96.31 \\
                      & 3 & 97.43 & 56.87 & 90.02 \\
                      & 4 & 96.83 & 46.56 & 77.20 \\
\midrule
One class per client  & 1 & 85.50 & 13.53 & 82.31 \\
                      & 2 & 76.10 & 10.02 & 70.76 \\
                      & 3 & 76.27 & 12.73 & 39.80 \\
                      & 4 & 74.77 & 13.31 & 27.56 \\
\bottomrule
\end{tabular}
\end{table}

Table~\ref{tab:n20_performance} compares the mean terminal validation
accuracy of Mixed, Krum, and iterative Multi-Krum. Mixed uses the same
replay results as Table~\ref{tab:n20_support}. To show how each
fixed baseline fares when the attacker knows the aggregation rule, we
report its lowest mean terminal validation accuracy across the tested
attacks. Mixed achieves higher mean
accuracy than Krum in all eight settings and than iterative Multi-Krum
in seven of eight. The largest gaps over iterative Multi-Krum occur
under the one-class-per-client partition: 36.47 and 47.21 percentage
points at $f=3$ and $f=4$, respectively.

Against its worst attack, Krum achieves 46.56--56.87\% validation accuracy
under the Dirichlet partition but only 10.02--13.53\% under the
one-class-per-client partition, close to random guessing on the 10-class
task. One possible explanation is that Krum selects only one upload per
round. Even when that upload is honest, it reflects training on just one
digit in the one-class setting. In contrast, averaging multiple uploads
can retain honest contributions from several classes. The results are
consistent with this explanation, but do not isolate the effect of
single-upload selection from the effect of poisoning.

Together, the static game and sequential replay connect equilibrium
policy design to the performance of those policies as the global model
evolves.

\FloatBarrier
\section{Conclusion}
\label{sec:conclusion}
We formulated Krum-family robust aggregation under static Byzantine
attacks as a finite zero-sum game and evaluated the resulting equilibrium
policies through sequential federated replay. The equilibrium defense
achieved higher mean terminal validation accuracy than Krum in all
evaluated settings and than iterative Multi-Krum in most settings. The
equilibrium policies vary with both the client partition and the number
of Byzantine clients. This supports
game-guided robust aggregation for 6G edge-intelligence deployments with
heterogeneous client trust.

\end{document}